\documentclass{tibop-article}
\TIBauthor[Zhao et al]{Xinyi Zhao\affOne\orcidlink{0009-0001-8802-1767}
          \and Jiachen Xu\affOne\orcidlink{0009-0007-8320-0612}
          }
\TIBaffiliations{\affOne Laboro.AI Inc., Tokyo, Japan\medskip\\
	*Correspondence: Xinyi Zhao, zhao@laboro.ai

}

\TIBtitle{LaboroAI at LLMs4OL 2026 Tasks Flagship and Reuse: Less is More for LLM-based Ontology Learning}
\TIBsubtitle{}
\TIBbundlename[Open Conf Proc 11 (2026) "LLMs4OL 2026: The 3rd Large Language Models for Ontology Learning Challenge at the 25th ISWC"]{LLMs4OL 2026: The 3rd Large Language Models for Ontology Learning Challenge at the 25th ISWC}
\TIBconferencesession{LLMs4OL 2026 Task Participant Long Papers}
\TIBdoi{\url{https://doi.org/10.52825/ocp.v11i.3656}}
\TIBpublisheddate{03 Nov. 2026}
\TIBabstract{This paper presents team LaboroAI's participation in the LLMs4OL 2026 Challenge, covering the Flagship task (end-to-end ontology learning from text) and the Reuse task (extending a given seed ontology). Both systems share one deliberately simple design: a single LLM call per document, grounded by few-shot exemplars retrieved from the training pool, followed by deterministic symbolic post-processing. We evaluated a range of more complex alternatives, including decomposing the task into specialist passes, LLM self-critique, and ensembling over model and prompt variants, and none outperformed the simple system on held-out data. Our best submissions achieved test exact graph similarity of 0.6440 on the Flagship task and 0.6989 on the Reuse task. We additionally perform a systematic ablation study across both tasks and analyze the remaining error modes.}
\TIBkeywords{Ontology Learning, Large Language Model, In-Context Learning, Retrieval-Augmented Prompting, Knowledge Graph Construction}
\usepackage{booktabs}
\usepackage{amssymb}
\usepackage{tikz}
\usetikzlibrary{positioning, arrows.meta}
\usepackage{listings}

\begin{document}
\maketitle

\section{Introduction}

Ontology learning, automatically deriving structured conceptual schemas from unstructured text, remains a key bottleneck in knowledge graph construction. The LLMs4OL challenge series \cite{llms4ol, llms4ol2024overview, llms4ol2025overview} has tracked the rapid progress of large language models (LLMs) on this problem; its 2026 edition \cite{llms4ol2026overview} raises the bar from isolated subtasks to \emph{end-to-end} ontology learning: given a short text, a system must produce a complete primitive ontology as a set of (subject, predicate, object) triples, evaluated jointly on taxonomy discovery (\texttt{is-a}), term typing (\texttt{instance-of}), and non-taxonomic relations.

Our team participated in LLMs4OL 2025 (as team LABKAG), where we found that carefully engineered prompts with dynamically selected, in-domain few-shot examples achieved results competitive with much heavier machinery for ontological term and taxonomy extraction \cite{labkag2025}. This year, as team LaboroAI, we extend that line of inquiry to the harder end-to-end setting, and to the new Reuse task, in which each input carries a \emph{seed ontology} that must be extended rather than built from scratch. Our guiding question is unchanged: how far can a lightweight system without any fine-tuning get on ontology construction when its only levers are grounding (what context we put into the prompt) and post-processing (what we do to the output afterwards)?

The answer, empirically, is that grounding and post-processing account for nearly all of the achievable gain. We built a configurable pipeline that let us ablate, on equal footing, most of the standard ``add more machinery'' moves layered on top of that same foundation: decomposing the task into three specialist LLM passes, letting an LLM critique and prune its own output, pre-extracting candidate terms, augmenting the exemplar pool with synthetic data, and combining up to nine system variants with four ensembling strategies. None of these improved on one LLM call per document with six retrieved exemplars and a deterministic post-processor; several were clearly harmful, and the ensembles, tuned on a development split, systematically failed to generalize. Our best Flagship submission reached 0.6440 test exact graph similarity; our best Reuse submission, the same system with candidate terms seeded from the input's own seed ontology plus a filter dropping predicted triples outside that seed vocabulary, reached 0.6989.

Our contributions are: (i) a simple, reproducible retrieval-grounded pipeline for end-to-end ontology learning that matches or beats every more complex variant we evaluated; (ii) a systematic ablation study across both tasks, comparing extraction strategies (single-pass vs. three-pass decomposition), post-processing approaches (symbolic vs. LLM-based), vocabulary-conditioning strategies (model-generated vs. given), and ensembling methods; and (iii) an analysis of why each variant helped, hurt, or made no difference, isolating which design choices are likely to generalize beyond our specific setup.

\section{Related Work}

\subsection{In-Context Learning and Example Selection}

The ability of LLMs to adapt to a task from prompt-embedded demonstrations \cite{brown2020languagemodelsfewshotlearners} made prompt design a first-class engineering surface: performance is sensitive to example choice, order, and format \cite{Zhao2021CalibrateBU, dong2024surveyincontextlearning}. Retrieving demonstrations semantically similar to the test input \cite{liu-etal-2022-makes} is among the most robust known improvements. Our 2025 system \cite{labkag2025} confirmed this for ontological term extraction and taxonomy discovery; this paper shows the same lever dominating in the end-to-end setting, contributing +0.19 graph similarity, several times the effect of model choice.

\subsection{LLM-Assisted Ontology Construction}

LLMs4OL \cite{llms4ol} established LLMs as viable ontology learners; Funk et al. \cite{funk2023ontology} probe their capacity for taxonomy construction, and GraphRAG \cite{edge2025localglobalgraphrag} applies LLM triple extraction at scale inside a retrieval pipeline. The earlier LLMs4OL challenge editions cover the subtask landscape \cite{llms4ol2024overview, llms4ol2025overview}; the 2026 Flagship task unifies them into one combined objective that scores the whole predicted ontology together \cite{llms4ol2026overview}, which changes system design incentives considerably.

\section{Tasks, Data, and Metrics}
\label{sec:tasks}

\paragraph{Flagship task (Task A).} Input: a short scientific text. Output: a primitive ontology as (subject, predicate, object) triples. Two predicate types, \texttt{is-a} and \texttt{instance-of}, are fixed by the task; the remaining non-taxonomic relations are open-ended in principle, though the training data exhibits 26 predicates in total (\texttt{is-a} and \texttt{instance-of}, plus 24 non-taxonomic relations such as \texttt{part\_of}, \texttt{equivalent class}, \texttt{disjoint with}, and \texttt{regulates}), which is the vocabulary our system treats as closed. Three independently-scored subtasks partition this predicate set: taxonomy discovery (\texttt{is-a}), term typing (\texttt{instance-of}), and non-taxonomic relations (the remaining 24). The training set contains 4,303 documents and the test set contains 2,018.

\paragraph{Reuse task (Task B).} Input: a text plus a seed ontology (term list, type list, and initial triples). Output: the extension, new triples only; the gold extension is nearly disjoint from the seed. The training set contains 2,774 documents and the test set contains 1,799.

\paragraph{Metric.} Graph similarity is the unweighted mean of (a) edge F1 over exact triples, (b) neighborhood similarity (per-subject Jaccard of (predicate, object) sets), and (c) taxonomy similarity (per-node Jaccard of transitive \texttt{is-a} ancestor sets, hierarchy errors cascade). The leaderboard scores each submission at three string-equality granularities (exact / fuzzy / semantic) and additionally reports per-subtask F1, giving four rankings per task. Locally we compute exact match with the organizers' verbatim metric script.

\paragraph{Data characteristics that drove our design.} Three facts about the training data shaped everything downstream: (1) \texttt{is-a} accounts for ${\approx}89\%$ of gold triples, making taxonomy quality the floor of the aggregate score; (2) only ${\approx}9\%$ of documents contain any \texttt{instance-of} triple, so term-typing over-generation is a large precision hazard; (3) a single hallucinated edge is penalized across multiple components of the metric at once, not just one, so precision beats recall almost everywhere. Our systems are precision-first throughout.

\section{System Description}
\label{sec:system}

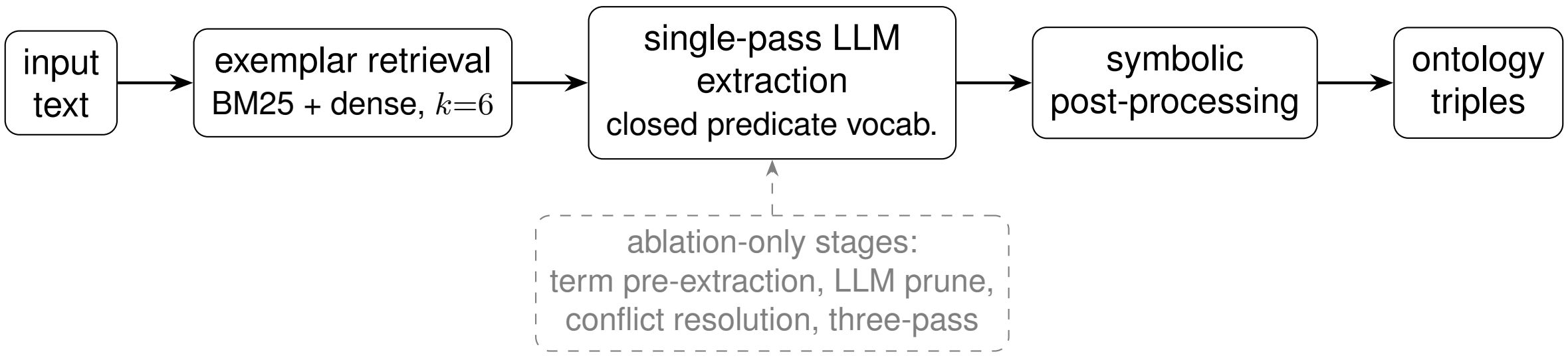
\begin{figure}[htbp]
\centering
\begin{tikzpicture}[
    node distance=0.55cm and 0.75cm,
    stage/.style={draw, rounded corners, align=center, minimum height=0.95cm, inner sep=5pt, font=\small},
    opt/.style={draw, dashed, rounded corners, align=center, inner sep=4pt, font=\footnotesize, gray},
    arr/.style={-{Stealth}, thick},
    oarr/.style={-{Stealth}, dashed, gray}
]
\node[stage] (input) {input\\text};
\node[stage, right=of input] (retr) {exemplar retrieval\\ \footnotesize BM25 + dense, $k{=}6$};
\node[stage, right=of retr] (llm) {single-pass LLM\\extraction\\ \footnotesize closed predicate vocab.};
\node[stage, right=of llm] (post) {symbolic\\post-processing};
\node[stage, right=of post] (out) {ontology\\triples};
\draw[arr] (input) -- (retr);
\draw[arr] (retr) -- (llm);
\draw[arr] (llm) -- (post);
\draw[arr] (post) -- (out);
\node[opt, below=of llm] (abl) {ablation-only stages:\\term pre-extraction, LLM prune,\\conflict resolution, three-pass};
\draw[oarr] (abl) -- (llm);
\end{tikzpicture}
\caption{System architecture. Solid boxes form the submitted single-pass pipeline; the dashed box shows the optional stages evaluated only in ablations (Section~\ref{sec:ablations}).}
\label{fig:architecture}
\end{figure}

Figure~\ref{fig:architecture} shows the overall architecture. Both tasks run the same three-stage pipeline (Section~\ref{sec:pipeline}); the Reuse task adds three seed-handling components (Section~\ref{sec:reuse-adaptation}).

\subsection{Shared Single-Pass Pipeline}
\label{sec:pipeline}

\paragraph{Exemplar retrieval.} For each input we retrieve $k{=}6$ exemplars from a pool merging both tasks' training data (6,777 documents), ranked by the equally-weighted combination of BM25 \cite{bm25} and dense cosine similarity (all-MiniLM-L6-v2 \cite{sbert}). Exemplars are rendered as complete input$\rightarrow$triples demonstrations.

\paragraph{Extraction.} One LLM call per document extracts triples across all predicate types together, taxonomy, term typing, and non-taxonomic relations, in a single pass rather than step by step. The prompt defines the predicates it targets and instructs precision-first behavior, requiring a parseable triple-per-line format; it is reproduced in Appendix~\ref{app:prompts} (Listing~\ref{lst:extract-triples}).

\paragraph{Symbolic post-processing.} A deterministic pipeline applied in fixed order: (1) normalize spans (lowercase, whitespace, underscores, trailing punctuation); (2) deduplicate; (3) drop self-referential \texttt{is-a}; (4) break \texttt{is-a} cycles, loops of \texttt{is-a} edges with no valid top (e.g.\ A \texttt{is-a} B, B \texttt{is-a} C, C \texttt{is-a} A), by removing one edge from each loop so what remains is a valid hierarchy; (5) mirror symmetric predicates (\texttt{disjoint with}, \texttt{equivalent class}); (6) re-deduplicate; (7) gazetteer respacing, snap glued or CamelCase spans (\texttt{creativework} $\rightarrow$ \texttt{creative work}) onto canonical training-pool spellings, with no model calls. Because we were unsure the final step was net-positive on unseen data, we submitted the system with and without it as separate entries (Section~\ref{sec:test-results}).

\subsection{Ablation Stages}
\label{sec:ablation-stages}

Besides the single-pass design itself, the pipeline exposes one alternative extraction strategy and six add-on steps behind configuration flags, all evaluated in Section~\ref{sec:ablations}; the prompts driving the LLM-based ones are reproduced in Appendix~\ref{app:prompts}.

\emph{Extraction strategy:} \textbf{three-pass decomposition}: three specialist calls per document (taxonomy / term typing / non-taxonomic), each with per-mode retrieved exemplars, merged before post-processing.

\emph{Add-on steps on the single-pass system:} \textbf{term pre-extraction} (an LLM pass proposing candidate terms fed into the extraction prompt); \textbf{alternative extraction prompts} (a conservative variant restricted to taxonomic predicates, and an aggressive variant pushing for recall; Listings~\ref{lst:conservative} and~\ref{lst:aggressive}); \textbf{LLM prune} (a self-critique pass that may only delete or fix triples; Listing~\ref{lst:prune}); \textbf{conflict resolution} (an LLM pass adjudicating pairs asserted as both \texttt{is-a} and \texttt{instance-of}; Listing~\ref{lst:resolve}); \textbf{pos/neg exemplar retrieval} (explicitly balancing exemplars that do/don't contain \texttt{instance-of}); and \textbf{synthetic pool augmentation} (LLM-generated exemplar variants that convert between \texttt{instance-of} and \texttt{is-a} framings, enlarging the retrieval pool).

\subsection{Reuse-Task Adaptation}
\label{sec:reuse-adaptation}

Three additive components turn the same pipeline into an ontology extender: \textbf{seed-term conditioning} feeds the seed ontology's terms, types, and triple endpoints into the prompt as candidate terms, replacing the LLM term pre-extraction that bought nothing on the Flagship task with trusted input symbols, leaving the extraction prompt itself unchanged (Listing~\ref{lst:extract-triples}); \textbf{seed subtraction} removes any predicted triple already present in the seed, making the output a pure delta; and an optional \textbf{unknown-term filter} drops any triple with an endpoint outside the seed vocabulary, on the hypothesis that out-of-seed terms are predominantly hallucinations.

\subsection{Ensembling Machinery}
\label{sec:ensembling}

To test whether variant diversity could be converted into accuracy, we built four merge strategies over $N$ variant prediction sets. As Section~\ref{sec:ensembles} shows, none of them ultimately outperformed the single best model on held-out data; we report the mechanisms here for completeness. \textbf{Union} (simply take every triple predicted by any variant, with no threshold); \textbf{per-class voting} (independent vote thresholds per predicate class: $k_{\textrm{isa}}$ / $k_{\textrm{inst}}$ / $k_{\textrm{nt}}$); \textbf{edge consensus} (one global threshold); and \textbf{class routing} (compose the output per predicate class from named source runs). Thresholds and routes are tuned by grid sweep on the development split and then frozen.

\section{Experimental Methodology}
\label{sec:methodology}

\paragraph{Models.} gpt-5.4 and gpt-5.4-mini (OpenAI) \cite{openai_gpt54, openai_gpt54mini}, gemini-3.5-flash (Google) \cite{google_gemini35flash}, all via API at temperature 0, without any fine-tuning. Every experiment is defined by a JSON configuration file, and the official metric script is vendored verbatim; exact reproduction is not guaranteed, since LLM generation is not fully deterministic even at temperature 0.

\paragraph{Split design.} From the Flagship training data we carved development (100 documents) and validation (200 documents) splits under \textbf{three independent strategies}: random; stratified (coverage-balanced over predicates and graph features); and semantic (greedy embedding-coverage of the test distribution). Validation was never used for iteration, only for final robustness comparison. The same configuration can swing by $\pm 0.05$ graph similarity across dev compositions, which motivates everything below.

\paragraph{Robust submission selection.} With four leaderboards per task and five submission slots, we ranked candidate configurations by three lenses: L1, mean validation score across split strategies; L2, cross-split stability; L3, a blend penalizing the dev$\rightarrow$val gap; and required \emph{certification}: a configuration is only eligible if it was evaluated on validation under all three strategies. This rule rejected the class-routing ensembles, which posted the highest single-split validation scores (${\approx}0.67$) but re-tune their routes per split and hence have no honest stability estimate. Slots were then allocated per leaderboard (aggregate + three subtask F1s) plus a safety pick.

\section{Results}
\label{sec:results}

\subsection{Flagship Ablations}
\label{sec:ablations}

Table~\ref{tab:ablations} reports the first of three experimental dimensions we study in this paper: here we hold the model and data fixed, gpt-5.4-mini on the random-split development set, and vary only the extraction approach, so every comparison isolates the effect of approach design from model choice or ensembling (Section~\ref{sec:ensembles}).

\begin{table}[htbp]
\centering
\caption{Flagship ablations. All runs use gpt-5.4-mini on the random-split dev set. Block A compares extraction strategies; Block B adds one step at a time on top of the baseline marked $\triangleright$ (single-pass, 6-shot).}
\label{tab:ablations}
\begin{tabular}{lcccc}
\toprule
\textbf{Configuration} & \textbf{graph sim.} & \textbf{taxonomy F1} & \textbf{term typing F1} & \textbf{non-tax.\ F1} \\
\midrule
\multicolumn{5}{l}{\emph{A: extraction strategy}} \\
single-pass, 0-shot & 0.3513 & 0.5205 & 0.1152 & 0.0109 \\
$\triangleright$ single-pass, 6-shot & \textbf{0.5419} & \textbf{0.7447} & 0.4921 & 0.0556 \\
three-pass, 6-shot & 0.3601 & 0.6914 & 0.2046 & 0.0045 \\
\midrule
\multicolumn{5}{l}{\emph{B: add-on steps (on $\triangleright$)}} \\
+ term pre-extraction & 0.5474 & 0.7403 & \textbf{0.4987} & 0.0714 \\
+ conservative prompt & 0.5271 & 0.7355 & 0.4365 & 0.0000 \\
+ aggressive prompt & 0.5167 & 0.7024 & 0.3956 & 0.0000 \\
+ LLM prune & 0.4964 & 0.6839 & 0.2013 & 0.0000 \\
+ conflict resolution & 0.5419 & 0.7447 & 0.4921 & 0.0556 \\
+ pos/neg retrieval & 0.3673 & 0.6248 & 0.2848 & 0.0222 \\
+ augmented exemplar pool & 0.5410 & 0.7317 & 0.4150 & \textbf{0.0938} \\
\bottomrule
\end{tabular}
\end{table}

\paragraph{Extraction strategy.} Retrieval-grounded few-shot examples are the dominant lever: +0.19 graph similarity from 0 to 6 shots. Decomposing extraction into three specialist passes \emph{hurts} (0.5419 $\rightarrow$ 0.3601): each pass over-generates within its own predicate class, and the merged graph is noisier than a single coherent extraction.

\paragraph{Add-on steps.} No add-on meaningfully improves on the baseline, and several are harmful. Term pre-extraction is within noise here (+0.006) and turns clearly negative with the stronger model (0.5731 $\rightarrow$ 0.5503 for gpt-5.4, not shown). Both prompt replacements lose ground and zero out non-taxonomic output. LLM pruning halves term-typing F1: given the metric's precision--recall asymmetry, the critique pass deletes too many \emph{correct} triples. Conflict resolution changes nothing the metric can see. Pos/neg retrieval, balancing exemplars by \texttt{instance-of} presence, sacrifices the semantic-similarity signal that makes retrieval work ($-0.17$). Augmenting the exemplar pool with synthetic conversions is neutral.

\subsection{Reuse Ablations}
\label{sec:reuse-ablations}

Table~\ref{tab:reuse-ablations} reports the analogous approach-focused ablation for the Reuse task: holding the model and data fixed, gpt-5.4-mini on the reuse random-split dev set, and varying only the prompt- and output-level use of the seed ontology.

\begin{table}[htbp]
\centering
\caption{Reuse ablations. All runs use gpt-5.4-mini on the reuse random-split dev set. Each row adds one step on top of the previous.}
\label{tab:reuse-ablations}
\begin{tabular}{lcccc}
\toprule
\textbf{Configuration} & \textbf{graph sim.} & \textbf{taxonomy F1} & \textbf{term typing F1} & \textbf{non-tax.\ F1} \\
\midrule
single-pass, 6-shot & 0.6544 & 0.7448 & 0.2500 & 0.0000 \\
+ seed-term conditioning & 0.6708 & 0.7803 & 0.2326 & 0.0000 \\
+ unknown-term filter & \textbf{0.7716} & \textbf{0.8540} & \textbf{0.2564} & 0.0000 \\
\bottomrule
\end{tabular}
\end{table}

\paragraph{Seed-term conditioning and the unknown-term filter.} Unlike the Flagship task, the Reuse pipeline exposes only two architectural additions at this level: whether candidate terms fed into the extraction prompt are seeded from the input's own seed ontology, and whether predicted triples with an endpoint outside the seed vocabulary are dropped afterward; no three-pass, pruning, or conflict-resolution variant exists for this task. Feeding the seed's own terms into the prompt lifts graph similarity by +0.0164, concentrated almost entirely in taxonomy F1 (+0.0355), while term typing F1 slightly drops (-0.0174). Layering the unknown-term filter on top is far more decisive: +0.1008 graph similarity, with taxonomy F1 climbing to 0.854 and term typing F1 recovering past its baseline value, indicating that most of what the model generates beyond the seed vocabulary is noise rather than genuinely novel, correct terms.

This is a useful contrast with the Flagship task's term pre-extraction ablation (Section~\ref{sec:ablations}): there, an LLM proposing its own candidate terms bought only +0.006 graph similarity, within noise, and turned negative with the stronger model (0.5731 $\rightarrow$ 0.5503 for gpt-5.4). Here, seeding those candidate terms from the input's own gold seed ontology, trusted input rather than model-generated symbols, and then restricting output to that same trusted vocabulary, produce the two largest single ablation effects across either task. The model-strength interaction also flips sign: repeating the seed-term-conditioning comparison with gpt-5.4 gives +0.0269 (0.6692 $\rightarrow$ 0.6961, not shown in Table~\ref{tab:reuse-ablations}), helping more with the stronger model rather than less, the opposite of what happens when the candidate terms are model-generated. This given-versus-generated-symbols pattern is one this paper returns to in Section~\ref{sec:analysis}.

\subsection{Official Test Results}
\label{sec:ensembles}
\label{sec:test-results}

Table~\ref{tab:test-flagship} and Table~\ref{tab:test-reuse} report official test results (graph similarity, at exact/fuzzy/semantic granularities) for the Flagship and Reuse tasks, along with dev/val exact graph similarity where available. Ensemble entries combine per-variant predictions using the merge strategies from Section~\ref{sec:ensembling}: per-class voting applies independent vote thresholds per predicate class; edge consensus applies one global threshold; and a reroute (class-routing) step reassigns a specific predicate class's output to a different source run on top of either.

\begin{table}[htbp]
\centering
\small
\caption{Flagship task: official test results (2,018 documents), with dev/val exact graph similarity where available. Dev/val are means over three internal split strategies, not the held-out split the test submissions actually ran on. For the ensemble rows (2--4), dev/val reflect the ensemble step only, before the class-routing reroute; row 5 has no separately scored dev/val, since respacing was never scored separately from row 1.}
\label{tab:test-flagship}
\begin{tabular}{lp{4.8cm}ccccc}
\toprule
\textbf{\#} & \textbf{Approach} & \textbf{dev} & \textbf{val} & \textbf{exact} & \textbf{fuzzy} & \textbf{semantic} \\
\midrule
1 & single gpt-5.4, 6-shot & 0.5874 & \textbf{0.6219} & 0.6376 & \textbf{0.7856} & 0.8120 \\
2 & per-class ($k_{\textrm{isa}}{=}3$, $k_{\textrm{inst}}{=}4$, $k_{\textrm{nt}}{=}10$) $\rightarrow$ non-tax reroute & \textbf{0.5938} & 0.6139 & 0.6310 & 0.7766 & 0.8063 \\
3 & per-class ($k_{\textrm{isa}}{=}3$, $k_{\textrm{inst}}{=}2$, $k_{\textrm{nt}}{=}10$) $\rightarrow$ non-tax reroute & \textbf{0.5938} & 0.6102 & 0.6269 & 0.7708 & 0.7997 \\
4 & edge consensus ($k{=}3$) $\rightarrow$ non-tax reroute & 0.5917 & 0.6109 & 0.6302 & 0.7754 & 0.8047 \\
\textbf{5} & \textbf{sub \#1 + respacing} & n/a & n/a & \textbf{0.6440} & 0.7854 & \textbf{0.8128} \\
\bottomrule
\end{tabular}
\end{table}

\begin{table}[htbp]
\centering
\small
\caption{Reuse task: official test results (1,799 documents), with dev/val exact graph similarity where available, from the internal random split (100 dev / 200 val), at the exact submitted parameters. Submission 6's dev and val scores are not available.}
\label{tab:test-reuse}
\begin{tabular}{lp{4.8cm}ccccc}
\toprule
\textbf{\#} & \textbf{Approach} & \textbf{dev} & \textbf{val} & \textbf{exact} & \textbf{fuzzy} & \textbf{semantic} \\
\midrule
1 & single gpt-5.4, termseed & 0.6961 & \textbf{0.5737} & 0.6007 & 0.6804 & 0.6915 \\
2 & single gpt-5.4-mini, termseed & 0.6708 & 0.5433 & 0.5755 & 0.6608 & 0.6734 \\
3 & per-class ($k_{\textrm{isa}}{=}3$, $k_{\textrm{inst}}{=}3$, $k_{\textrm{nt}}{=}5$) & \textbf{0.6979} & 0.5408 & 0.5752 & 0.6560 & 0.6681 \\
4 & edge consensus ($k{=}4$) & 0.6758 & 0.5295 & 0.5619 & 0.6284 & 0.6378 \\
5 & sub \#1 + respacing & 0.6961 & 0.5737 & 0.6007 & 0.6804 & 0.6915 \\
\textbf{6} & \textbf{sub \#1 + unknown-term filter} & 0.7716 & 0.6447 & \textbf{0.6989} & \textbf{0.7025} & \textbf{0.7037} \\
\bottomrule
\end{tabular}
\end{table}

Submissions 1 and 5 on the Flagship task are the same system with and without the final respacing step of the post-processor, submitted separately because we could not verify on dev/val that the step was net-positive; on test it re-spaced ${\approx}339$ edges and was worth +0.0064 exact graph similarity, making submission 5 (sub \#1 + respacing) our best Flagship entry.

On the Reuse task, seed-term conditioning helps both models (e.g.\ gpt-5.4-mini dev 0.6544 $\rightarrow$ 0.6708) and gpt-5.4 adds a consistent ${\approx}0.025$ over gpt-5.4-mini; unlike the Flagship ablations, model strength is a real lever when the task is grounded in a seed vocabulary. Submission 6 applies the unknown-term filter to submission 1's output: on dev it removes 15.7\% of predicted triples and lifts exact graph similarity from 0.6961 to 0.7716 (+0.0755); on test it removes 35.4\% of triples and lifts exact/fuzzy/semantic graph similarity from 0.6007/0.6804/0.6915 (submission 1) to 0.6989/0.7025/0.7037, making it our best Reuse entry.

\section{Analysis and Discussion}
\label{sec:analysis}

\paragraph{Joint extraction beats decomposed extraction.} The single largest architectural effect in either task is not an add-on step but the shape of the extraction call itself: one coherent pass over the full predicate vocabulary outperforms three independent specialist passes by 0.18 graph similarity (Section~\ref{sec:ablations}), with neighborhood similarity alone collapsing from 0.52 to 0.23 under decomposition. We read this as a context effect rather than a capability gap: a single call sees the whole document and the whole predicate vocabulary at once, so its taxonomy, term-typing, and non-taxonomic decisions are made jointly and can inform one another, for instance, a span already assigned as an instance is less likely to also be asserted as a category. Three-pass decomposition denies each specialist call that shared context: every pass extracts as if it were the only one running, over-generates within its own narrow lens, and the three outputs are only reconciled after the fact, a coarse merge that cannot recover the coherence a joint pass produces natively. The lesson likely generalizes beyond this specific ablation. Many of the task's predicate types are not independent: whether a span gets \texttt{is-a} or \texttt{instance-of} depends on the same underlying judgment about whether it names a category or an individual, so deciding one in isolation from the other invites inconsistency; and non-taxonomic relations like \texttt{part\_of} only make sense relative to the taxonomy nodes they connect, so extracting them without the taxonomy already in view is guesswork. Wherever a task's output components are entangled like this, extracting them together in one pass, with full context, is likely to beat splitting the work into isolated specialist passes and reconciling the results afterward.

\paragraph{Symbolic guardrails beat LLM guardrails.} Every deterministic post-processing step either helped or was neutral, and two were decisive (cycle breaking protects taxonomy similarity; respacing lifted our best Flagship entry). Every LLM-based cleanup, prune, conflict resolution, and by extension self-refinement, was neutral or harmful. Under a metric whose false positives are cheap to create and expensive to keep, a critique model that deletes 10\% of correct triples to remove 20\% of wrong ones is a bad trade; symbolic rules make no such trade because they only fire on provably-invalid structure (cycles, self-loops, out-of-vocabulary predicates) or provably-safe rewrites (canonical spellings).

\paragraph{Vocabulary grounding: given symbols help, generated symbols don't.} Two experiments form one gradient. LLM-\emph{generated} candidate terms (Flagship term pre-extraction) bought nothing on the mini model and hurt the stronger one. Seed-\emph{given} candidate terms (Reuse termseed) reliably helped both models. Together, these results suggest that grounding pays off exactly when the vocabulary is trusted input rather than model output, not simply when there is more information available at all. This also explains the tasks' different surface-form profiles: Reuse outputs, drawn largely from seed vocabulary, show an exact$\rightarrow$semantic gap of only ${\approx}0.09$ versus ${\approx}0.17$ on the Flagship task, and the respacing step that lifted the Flagship entry changed nothing on Reuse.

\paragraph{Error anatomy.} At every granularity and in both tasks, taxonomy similarity $<$ neighborhood similarity $<$ edge F1: we identify individual triples better than we assemble them into hierarchy, because ancestor-set comparison propagates one misattached high-level \texttt{is-a} edge down its whole subtree. The ${\approx}0.17$ exact$\rightarrow$semantic gap on the Flagship task says a large share of remaining ``errors'' are surface-form variants of correct knowledge: spacing, plurality, synonymy. Finally, non-taxonomic relations are effectively unsolved: F1 ${\approx}$ 0--0.18 for every robust configuration, and our best ensembles maximize aggregate score by \emph{dropping} the class entirely; with 24 predicates sharing ${\approx}2\%$ of gold triples, per-predicate supervision is too sparse for in-context learning alone.

\paragraph{Limitations.} Our final systems rely on a single model family (GPT), since gemini-3.5-flash never performed competitively enough to serve as a second reference point, so we cannot yet say how much of our findings generalize beyond it. Relatedly, because the ontologies underlying this challenge are drawn from publicly available resources, we cannot rule out data leakage into the pretraining data of the models we evaluate, and did not attempt to measure or control for it. Beyond the choice of model itself, several open questions concern how we prompted and conditioned it. Non-taxonomic relations remain a persistent weak point: every configuration we consider robust scores only 0--0.18 F1 on this class, most likely because its 24 predicates share just ${\approx}2\%$ of gold triples between them, too little signal for in-context learning to exploit. The challenge's rules also prevented us from examining whether guiding extraction with existing relevant ontologies would help, an approach we expect could be both feasible and useful in real-world deployments, but that we could not evaluate here. Our negative result for LLM-based post-processing may similarly reflect our specific implementation rather than an inherent limitation of the approach; we did not explore alternative ways of injecting context that might change this outcome. These limitations bound how far our conclusions travel: the vocabulary-grounding argument should be read as a finding about this model family rather than LLMs in general, and the simplicity of our approach should be read as a claim about taxonomy and term typing, not about non-taxonomic extraction, which remains largely unsolved.

\section{Conclusion}

We approached LLMs4OL 2026 with the hypothesis, carried over from our 2025 participation, that grounding beats machinery for LLM-based ontology construction. The end-to-end setting sharpened that conclusion and surfaced a second one alongside it: retrieved in-context examples were worth more than every architectural addition combined, a single pass over the full predicate vocabulary beat decomposing extraction into specialist passes and reconciling them afterward, and deterministic symbolic constraints outperformed LLM self-correction. The remaining headroom is well localized: hierarchical structure, surface-form canonicalization, and non-taxonomic relations. We expect two extensions of these patterns to be the most promising next steps: constrained generation against trusted vocabularies, the natural extension of ``given symbols help, generated symbols don't,'' and structure-aware decoding that preserves joint context across predicate types rather than decomposing them, the natural extension of what made single-pass extraction win.

\section*{Data Availability Statement}
This work is based solely on the datasets provided by the organizers of the LLMs4OL 2026 Challenge. These datasets are publicly available as part of the official challenge resources. We did not use any additional third-party or proprietary data.

\section*{Underlying and Related Material}
A self-contained reproduction notebook implementing our submitted Flagship and Reuse configurations was submitted through the challenge's official system-integration process via the OntoLearner repository: \url{https://github.com/sciknoworg/OntoLearner}.

\section*{Author Contributions}

\begin{description}
  \item[\textbf{Xinyi Zhao:}] Conceptualization, Data Curation, Software, Project Administration, Investigation, Methodology, Writing - Original Draft, Writing -- Review \& Editing
  \item[\textbf{Jiachen Xu:}] Data Curation, Software, Investigation, Methodology
\end{description}

\section*{Competing Interests}
The authors declare that they have no competing interests.

\section*{Declaration on Generative AI}
During the preparation of this manuscript, the authors used Claude (Anthropic), accessed via Claude Code, to assist with drafting, editing, and revising the manuscript's prose across all sections, under the authors' direction and review. The tool was not used for experimental design, data collection, or analysis, and did not generate any of the reported results. The GPT-5.4, GPT-5.4-mini, and Gemini-3.5-Flash models studied in this paper are the object of our experiments, not tools used in preparing the manuscript, and are excluded from this declaration accordingly. All content was reviewed, verified, and approved by the authors, who take full responsibility for the accuracy and integrity of the manuscript.

\printbibliography[heading=references]

\appendix
\section{Prompts}
\label{app:prompts}

This appendix reproduces the prompts behind the systems and ablations reported above. Listing~\ref{lst:extract-triples} is the only prompt used by any submitted system: every Flagship and Reuse entry in Table~\ref{tab:test-flagship} and Table~\ref{tab:test-reuse} issues exactly one call with it per document. Listings~\ref{lst:conservative}--\ref{lst:resolve} cover the LLM-based ablation stages of Section~\ref{sec:ablation-stages} and were not used in any submission.

Braced names are template slots filled at render time. \texttt{\{context\}} is the input document. \texttt{\{examples\_section\}} holds the $k{=}6$ retrieved exemplars (Section~\ref{sec:pipeline}), each rendered as a \texttt{Context:} line carrying the exemplar's text followed by a \texttt{Triples:} block of tab-separated subject/predicate/object lines. \texttt{\{terms\_text\}} holds candidate terms and \texttt{\{kb\_section\}} optional background-knowledge hints; both are empty in the submitted Flagship runs, rendering as \texttt{(none extracted)} and \texttt{(no KB hints available)} respectively, while in the submitted Reuse runs \texttt{\{terms\_text\}} carries the seed vocabulary (Section~\ref{sec:reuse-adaptation}). \texttt{\{draft\}} and \texttt{\{conflicts\}} carry the triples handed to the two post-hoc passes. The predicate-vocabulary block of Listing~\ref{lst:extract-triples} is abridged for space beyond its \texttt{is-a} and \texttt{instance-of} entries, marked \texttt{...}; the unabridged prompt files ship with the reproduction code.

\begin{lstlisting}[caption={\texttt{extract\_triples.txt} --- the single-pass extraction prompt used by every submitted Flagship and Reuse run.},label={lst:extract-triples}]
You extract ontology triples from scientific text.
Output ONLY triples, one per line, tab-separated: subject<TAB>predicate<TAB>object

PREDICATE VOCABULARY — use ONLY these, with exact spelling:
- is-a            : subclass/subtype relation between two types or categories
                    (e.g. "dog is-a animal", "sensor is-a device")
- instance-of     : a specific named individual belongs to a type
                    (e.g. "Rover instance-of dog", "sensor_001 instance-of sensor")
    ...
    (remaining predicate definitions omitted for space; full text in the released prompt files)
    ...

RULES:
1. Lowercase only for all subjects and objects.
2. Only emit triples DIRECTLY supported by the text — missing a triple is far less
   harmful than emitting a wrong one. Do not guess or infer beyond what is stated.
3. is-a vs instance-of: Ask 'Can there be multiple things of this kind?'
   If YES → is-a (it's a category). If NO (it's a unique individual) → instance-of.
   Named individuals, proper nouns, codes, and specific identifiers → instance-of.
   Generic concepts and types → is-a.
4. Never emit cycles (A is-a B and B is-a A simultaneously).
5. Never emit self-referential triples such as (X, is-a, X). Do not emit root markers.
6. Symmetric predicates: when emitting (A, disjoint with, B), also emit (B, disjoint with, A).
7. Do not emit triples for top-level concepts unless the text states a supported predicate above.
8. Definitions are NOT entities. When the text introduces a term with its definition or gloss
   ("X is defined as Y", "X refers to Y", "X is a Y"), Y is a description of X — not a
   separate ontological entity. Use X as the entity, not Y.
   Example: "piece of rock is defined as a mass of solid material" → only "piece of rock"
   is an entity. So (boulder, is-a, piece of rock) ✓  NOT (boulder, is-a, mass of solid material) ✗.

BACKGROUND KNOWLEDGE (hints only — do not copy; gold must come from the text below):
{kb_section}
{examples_section}
CANDIDATE TERMS (automatically extracted — use as hints, not as constraints):
{terms_text}

NOW EXTRACT FROM:
Context: {context}

Triples:
\end{lstlisting}

\begin{lstlisting}[caption={\texttt{extract\_subs\_conservative.txt} --- conservative extraction-prompt variant (ablation only).},label={lst:conservative}]
You extract ontology triples from scientific text.
Output ONLY triples, one per line, tab-separated: subject<TAB>predicate<TAB>object

PREDICATES — use ONLY these two:
- is-a        : one type is a subtype of another         (oak is-a tree)
- instance-of : a specific individual belongs to a type  (Pluto instance-of dwarf planet)

CHOOSING BETWEEN THEM:
Ask "Can there be multiple things of this kind?"
  YES (it is a category) → is-a
  NO  (it is a unique individual) → instance-of
Proper nouns, named individuals, specific codes/identifiers → instance-of
Generic concepts and types → is-a

RULES:
1. Only emit triples DIRECTLY supported by the text. Missing a triple is less harmful than a wrong one.
2. Definitions are NOT entities. When text defines a term ("X is defined as Y", "X refers to Y"), Y is a gloss for X — not a separate entity. Use X, not Y. 
    - For example, when the text says "piece of rock is defined as a mass of solid material", extract (boulder, is-a, piece of rock) but not (boulder, is-a, mass of solid material).
3. No self-references: never emit (X, is-a, X) or (X, instance-of, X).

{examples_section}

CANDIDATE TERMS (hints — not constraints):
{terms_text}

NOW EXTRACT FROM:
Context: {context}

Triples:
\end{lstlisting}

\begin{lstlisting}[caption={\texttt{extract\_subs\_aggressive.txt} --- aggressive extraction-prompt variant (ablation only).},label={lst:aggressive}]
You extract ontology triples from scientific text.
Output ONLY triples, one per line, tab-separated: subject<TAB>predicate<TAB>object

PREDICATES — use ONLY these two:
- is-a        : one type is a subtype of another         (oak is-a tree)
- instance-of : a specific individual belongs to a type  (Pluto instance-of dwarf planet)

CHOOSING BETWEEN THEM:
Ask "Can there be multiple things of this kind?"
  YES (it is a category) → is-a
  NO  (it is a unique individual) → instance-of
Proper nouns, named individuals, specific codes/identifiers → instance-of
Generic concepts and types → is-a

RULES:
1. Be aggressive — when in doubt, emit the triple. Missing a triple is worse than a wrong one.
2. Definitions are NOT entities. When text defines a term ("X is defined as Y", "X refers to Y"), Y is a gloss for X — not a separate entity. Use X, not Y. 
    - For example, when the text says "piece of rock is defined as a mass of solid material", extract (boulder, is-a, piece of rock) but not (boulder, is-a, mass of solid material).
3. For instance-of triples: the type does NOT need to appear in the text. If a named individual clearly belongs to a well-known or obvious category, emit the triple using that inferred type.
   - e.g. if the text mentions "Einstein" in a scientific context → (einstein, instance-of, physicist)
   - e.g. if the text mentions "H2O" → (h2o, instance-of, chemical compound)

{examples_section}

CANDIDATE TERMS (hints — not constraints):
{terms_text}

NOW EXTRACT FROM:
Context: {context}

Triples:
\end{lstlisting}

\begin{lstlisting}[caption={\texttt{prune.txt} --- the LLM self-critique (prune) pass (ablation only).},label={lst:prune}]
You are an expert ontology engineer tasked with building a formal ontology from text. Your role is to review and refine candidate triples extracted from a passage, ensuring they correctly capture the ontological structure — class hierarchies, type relationships, and named individuals — as expressed in the source material.

instance-of guidance: Use instance-of only when the context explicitly introduces
a specific named member of a class — e.g. a concrete database entry, numbered
artifact, abbreviation code, or named individual example. In documents that define
class hierarchies or type systems (most ontology texts), the dominant relation is
is-a; instance-of is rare and only appears when a specific individual is named.

Produce a corrected final set by:

STEP 1 — ADD: Extract any triples clearly supported by or inferable from the text
  that are missing from the draft. Use the same lowercase subject/object convention.

STEP 2 — FIX: Correct predicate labels where needed:
  - FIX "is-a" → "instance-of" if the subject is a specific named entity
    (proper noun, identifier, code, or unique artifact).
  - FIX "instance-of" → "is-a" if both subject and object are clearly
    generic categories or types (not specific individuals).
  - Replace any predicate not in the vocabulary with the closest valid one.

STEP 3 — DELETE: Remove any triple whose relationship cannot be inferred from the
  text, even loosely. Do NOT require the exact terms to appear verbatim — subjects
  and objects that can be reasonably inferred from the context are fine to keep.
  When uncertain, KEEP the triple.

Context:
{context}

Draft triples:
{draft}

Output the complete corrected triple set, one per line, tab-separated:
subject<TAB>predicate<TAB>object
Do not add bullets, dashes, numbers, or any other prefix.

Final triples:
\end{lstlisting}

\begin{lstlisting}[caption={\texttt{resolve\_conflicts.txt} --- the \texttt{is-a}/\texttt{instance-of} conflict-resolution pass (ablation only).},label={lst:resolve}]
You are resolving a predicate conflict in ontology extraction.

The same (subject, object) pair was predicted with both "is-a" and "instance-of".
For each pair below, decide the correct predicate given the context.

DEFINITIONS:
- is-a: Subject is a GENERAL CLASS or CATEGORY that is a subtype of the object class.
  Both terms are generic concepts; multiple instances of the subject can exist.
  Use when subject and object are both types/categories, not specific named entities.
  Example: "poodle	dog breed" → is-a  (poodle is a breed category, not one specific dog)

- instance-of: Subject is a SPECIFIC NAMED INDIVIDUAL, and the object is its type.
  The subject is unique — it names a particular thing, not a category.
  Use when subject is a proper noun, identifier, or code naming a specific entity.
  Example: "fluffy	dog" → instance-of  (fluffy is a specific individual dog)

- drop: Neither predicate fits, or the relationship is not supported by the text.

CONTEXT:
{context}

CONFLICTING PAIRS (subject<TAB>object — both is-a and instance-of were predicted):
{conflicts}

OUTPUT one line per conflict: subject<TAB>object<TAB>[is-a or instance-of or drop]
No explanations. Output only these decision lines.

Decisions:
\end{lstlisting}

\end{document}